\pdfoutput=1
\documentclass[11pt]{article}

\usepackage[unicode]{hyperref}
\usepackage[preprint]{acl}

\usepackage{times}
\usepackage{latexsym}
\usepackage[T1]{fontenc}
\usepackage[utf8]{inputenc}
\usepackage{microtype}
\usepackage{inconsolata}
\usepackage{graphicx}
\usepackage{multirow}
\usepackage{amsmath}
\usepackage{amssymb}
\usepackage{float}
\usepackage{enumitem}
\usepackage{tabularx}
\usepackage{seqsplit}

\newcommand{\tabH}{\rule{0pt}{2.3ex}}

\newcommand{\bhline}{\noalign{\hrule height 1.2pt}}
\newcommand{\footlink}[1]{\footnote{\url{#1}}}

\newcommand{\hf}[1]{\href{https://huggingface.co/#1}{#1}}
\newcommand{\footsep}{{$^{,}$}}
\newcommand{\para}[1]{\vspace{1ex}\noindent\texttt{\textbf{#1}}\hspace{2ex}}

\newcommand{\RuriPTSmall}{{$\text{Ruri-PT}~\text{v1}\text{ small}$}}
\newcommand{\RuriPTBase}{{$\text{Ruri-PT}~\text{v1}\text{ base}$}}
\newcommand{\RuriPTLarge}{{$\text{Ruri-PT}~\text{v1}\text{ large}$}}

\newcommand{\RuriPTThirdLarge}{{$\text{Ruri-PT}~\text{v3}\text{ 310M}$}}

\newcommand{\RuriRerankerLarge}{{$\text{Ruri-Reranker}~\text{large}$}}

\title{Ruri v2 and v3: Scaling Synthetic Training Data\\for Japanese Text Embeddings\thanks{\protect\hypertarget{Hfootnote.1}{}
This paper is a revised English translation of our article published in Japanese in the \textit{Journal of Natural Language Processing}, Vol.~33, No.~2, pp.~591--629~\cite{RuriJNLP}. This version corrects several model specifications and training details and adds Section~\ref{sec:subsequent}.
\copyright{} The Association for Natural Language Processing (Licensed under CC BY 4.0, \url{https://creativecommons.org/licenses/by/4.0/}).
Parts of this paper are based on our previous arXiv report~\cite{Ruri} and our paper presented at the 31st Annual Meeting of the Association for Natural Language Processing~\cite{RuriNLP2025}.
}}

\author{
Hayato Tsukagoshi \hspace{4ex} Ryohei Sasano \\
Graduate School of Informatics, Nagoya University \\
\texttt{research.tsukagoshi.hayato@gmail.com} \hspace{2ex} \texttt{sasano@i.nagoya-u.ac.jp}\\
}

\begin{document}
\maketitle

\begin{abstract}
We report the development of Ruri v2 and v3, general-purpose Japanese text embedding models.
For Ruri v2, we found that merging two models independently pre-trained on different datasets improved retrieval performance.
For Ruri v3, we generated search queries from Japanese Web documents and translated English text pairs into Japanese.
Together with existing datasets, these data yielded approximately 216 million pairs for contrastive pre-training.
We also employed ModernBERT-Ja to extend the maximum input length from 512 to 8,192 tokens.
On the 16 datasets of the Japanese Massive Text Embedding Benchmark (JMTEB) used in this study, Ruri v3 310M achieved an average score of 77.24.
Even the smallest model, Ruri v3 30M, achieved a score comparable to that of Ruri v2 large (74.51 vs.~74.55).
\end{abstract}

\renewcommand*{\arraystretch}{1.1}

\section{Introduction}

Text embeddings are used for various natural language processing tasks such as document retrieval, semantic textual similarity (STS), and clustering.
General-purpose embedding models are typically trained on a large number of text pairs covering various tasks~\cite{E5,mE5,GTE,BGE,JinaBERT,nomic}.
However, when we started developing Ruri, few Japanese datasets were available for this purpose, particularly for retrieval.

In our previous work, we developed Ruri, a series of general-purpose Japanese text embedding models~\cite{Ruri}.
Hereafter, we refer to these models as Ruri v1.
In addition to collecting existing Japanese datasets, we generated questions and search queries from Wikipedia articles using large language models (LLMs).
We found that the use of these synthetic data for contrastive pre-training improved retrieval performance.
However, most of the synthetic data were generated from a single source, i.e., Wikipedia.

In this paper, we report the development of Ruri v2 and v3.
For Ruri v2, we increased the amount of synthetic data by generating summaries of research project descriptions and Web documents.
However, pre-training on the resulting dataset alone did not consistently improve performance over Ruri v1.
We therefore trained two models of each size separately on the v1 and v2 datasets and averaged their parameters prior to fine-tuning.

For Ruri v3, we further diversified the training data in two ways.
First, we generated search queries and titles from Japanese Web documents.
Second, we translated English text pairs originally collected for training embedding models into Japanese.
We also employed ModernBERT-Ja~\cite{modernbert-ja} as the base model to deal with documents longer than 512 tokens.
Table~\ref{tab:model-summary} shows the specifications and evaluation results of the Ruri models.

\begin{table*}[t]
\small
\centering
\tabcolsep 7pt
\begin{tabular}{lrrrrrc}
\bhline
\tabH Model ID & \#Params. & Excl. Emb. & Vocab. & Dim. & Context Len. & JMTEB Avg.\\
\bhline
\multicolumn{7}{c}{\tabH Ruri v1} \\
\hline
\tabH \hf{cl-nagoya/ruri-small} & 68M & 43M & 32,768 & 768 & 512 & 71.53\\
\hf{cl-nagoya/ruri-base} & 111M & 86M & 32,768 & 768 & 512 & 71.91\\
\hf{cl-nagoya/ruri-large} & 337M & 304M & 32,768 & 1,024 & 512 & 73.31\\
\hline
\multicolumn{7}{c}{\tabH Ruri v2} \\
\hline
\tabH \hf{cl-nagoya/ruri-small-v2} & 68M & 43M & 32,768 & 768 & 512 & 73.30\\
\hf{cl-nagoya/ruri-base-v2} & 111M & 86M  & 32,768 & 768 & 512 & 72.48\\
\hf{cl-nagoya/ruri-large-v2} & 337M & 304M & 32,768 & 1,024 & 512 & 74.55\\
\hline
\multicolumn{7}{c}{\tabH Ruri v3} \\
\hline
\tabH \hf{cl-nagoya/ruri-v3-30m} & 37M & 10M & 102,400 & 256 & 8,192 & 74.51\\
\hf{cl-nagoya/ruri-v3-70m} & 70M & 31M & 102,400 & 384 & 8,192 & 75.48\\
\hf{cl-nagoya/ruri-v3-130m} & 132M & 80M & 102,400 & 512 & 8,192 & 76.55\\
\hf{cl-nagoya/ruri-v3-310m} & 315M & 236M & 102,400 & 768 & 8,192 & 77.24\\
\bhline
\end{tabular}
\caption{
Overview of the Ruri model series.
The model names 30M, 70M, 130M, and 310M follow those of the base models.
Parameter counts are rounded to the nearest million, with and without the token embedding matrix (``Excl. Emb.'').
}
\label{tab:model-summary}
\end{table*}

The models and datasets developed in this work are publicly available\footlink{https://huggingface.co/collections/cl-nagoya/ruri-japanese-general-text-embeddings}\footsep\footlink{https://huggingface.co/collections/cl-nagoya/ruri-v3}.

\section{From Ruri v1 to Ruri v2}

\subsection{Contrastive Pre-training}
\label{sec:contrastive-pre-training}

We train Ruri v1 and v2 in two stages, following previous studies~\cite{E5,GTE,BGE}.
First, we train the models on a large number of weakly supervised text pairs using a contrastive loss~\cite{InfoNCE}.
We refer to this stage as contrastive pre-training.
We then fine-tune the models on a smaller amount of high-quality data.

\subsubsection{Pre-training Dataset for Ruri v1}

Table~\ref{tab:contrastive-pretraining-datasets-v1} shows the datasets used for contrastive pre-training of Ruri v1~\cite{Ruri}.
We briefly describe how we constructed these datasets.

\begin{table*}[t]
\footnotesize
\centering
\tabcolsep 3.5pt
\begin{tabular}{llllccr}
\bhline
\tabH Source & Query & Positive & Negative & Neg. Mining & Synthetic & Examples\\
\bhline
\tabH Wikipedia (1) & section title & 1 paragraph & 1 paragraph & random & & 19,361,464\\
Wikipedia (3) & section title & 3 paragraphs & 3 paragraphs & random & & 10,010,462\\
Wikipedia (long)  & title / abstract & abstract / body & abstract / body & random & & 7,889,486\\
Wiktionary & title + body & body & body & random & & 697,405\\
WikiBooks  & section title & 1 paragraph & 1 paragraph & random & & 314,207\\
\hline
\tabH MQA & title & body & body & BM25 & & 25,165,824\\
\hline
\tabH CC News (long)  & title & body & body & BM25 & & 6,248,336\\
CC News (short) & random sentence & sentence in same article & sentence & random & & 2,795,632\\
\hline
\tabH AutoWikiQA (MX)  & query & passage & passage & BM25 & \checkmark & 11,563,562\\
AutoWikiQA (Nemo)  & query & passage & passage & BM25 & \checkmark & 495,062\\
\hline
\tabH JRC & section title & section body & section body & BM25 & & 131,072\\
\hline
\tabH Wiki Atomic Edits & original sentence & edited sentence & sentence & random & & 3,679,939\\
AutoWikiNLI & premise & entailment & contradiction & & \checkmark & 203,147\\
JSNLI  & premise & entailment & contradiction & & & 180,146\\
\hline
\tabH Total & & & & & & 88,735,744\\
\bhline
\end{tabular}
\caption{
Datasets used for contrastive pre-training of the v1 models.
}
\label{tab:contrastive-pretraining-datasets-v1}
\end{table*}

\para{Existing Datasets}
We converted the following six datasets to a common format.
Japanese Wikipedia\footlink{https://huggingface.co/datasets/hpprc/jawiki},
WikiBooks\footlink{https://huggingface.co/datasets/hpprc/jawiki-books},
Wiktionary\footlink{https://huggingface.co/datasets/hpprc/jawiki-wiktionary},
the Japanese subset of MQA\footlink{https://huggingface.co/datasets/clips/mqa},
the Japanese subset of CC News\footlink{https://huggingface.co/datasets/intfloat/multilingual_cc_news},
and the Japanese Research Corpus (JRC)\footlink{https://huggingface.co/datasets/kunishou/J-ResearchCorpus}\footsep\footnote{
JRC contains articles from several Japanese academic journals.
We excluded articles from the \textit{Journal of Natural Language Processing} since they are used in the evaluation datasets of JMTEB~\cite{JMTEB}.
}.
As preprocessing, we applied NFKC normalization and removed invisible characters.
Using these data, we constructed datasets consisting of text pairs and text triplets suitable for contrastive learning.

We also prepared existing text-pair and text-triplet datasets by standardizing their formats and applying common preprocessing.
These include JSNLI~\cite{JSNLI}, a Japanese translation of the English Stanford NLI (SNLI) dataset~\cite{SNLI}, and Wiki Atomic Edits~\cite{WikiAtomicEdits}, which contains sentence pairs before and after Wikipedia edits.

\para{Synthetic Datasets}
Several studies have investigated the use of synthetic data for training text embedding models~\cite{SynCSE,Mistral-E5,Sato2024,Gecko}.
For Ruri v1, we generated two datasets from Japanese Wikipedia, one for question answering (QA) and the other for natural language inference (NLI).

\begin{description}[leftmargin=0.5cm]
\item[AutoWikiQA]{
This dataset contains pairs of questions or search queries and their answers, generated from passages randomly extracted from Wikipedia\footlink{https://huggingface.co/datasets/cl-nagoya/auto-wiki-qa}.
For data generation, we mainly use Swallow-MX\footlink{https://huggingface.co/tokyotech-llm/Swallow-MX-8x7b-NVE-v0.1}, a model obtained by continual pre-training of Mixtral-8x7B\footlink{https://huggingface.co/mistralai/Mixtral-8x7B-Instruct-v0.1} on a large Japanese corpus, as well as Nemotron-4 340B~\cite{Nemotron}.
We refer to the subset generated by Swallow-MX as AutoWikiQA (MX), and the subset generated by Nemotron-4 340B as AutoWikiQA (Nemo).
As source texts for generating questions and answers, we use three consecutive paragraphs randomly extracted from Wikipedia articles.
We generated approximately 2.5 million QA examples.
Table~\ref{tab:contrastive-pretraining-datasets-v1} reports the number of training instances after preprocessing and negative mining.
}

\item[AutoWikiNLI]{
This synthetic NLI dataset is generated using Nemotron-4 340B\footlink{https://huggingface.co/datasets/cl-nagoya/auto-wiki-nli-reward}.
For each sentence sampled from Wikipedia, we generate two hypotheses, one that contradicts the sentence and one that follows from it.
We generate them in this order to obtain hard negative examples\footnote{
When we generated the entailed hypothesis first, the contradictory hypothesis was often simply its negation. We therefore reversed the order.
}.
To remove low-quality hypotheses, we score the generated outputs using the reward model of Nemotron-4 340B\footlink{https://build.nvidia.com/nvidia/nemotron-4-340b-reward} and remove the bottom 20\% of examples based on the score.
}
\end{description}

For datasets marked BM25 in Table~\ref{tab:contrastive-pretraining-datasets-v1}, we retrieve documents similar to the query and use them as hard negatives.
We build a separate BM25 index for each dataset to reduce the cost of indexing and retrieval.

\subsubsection{Pre-training Dataset for Ruri v2}

Table~\ref{tab:contrastive-pretraining-datasets-v2} shows the data included in the v2 dataset.
For Ruri v2, we increase both the number of LLMs used for data generation and the variety of source documents.
Specifically, in addition to the LLMs used for v1, we use LLM-jp 3 13B~\cite{LLMjp}\footlink{https://huggingface.co/llm-jp/llm-jp-3-13b},
Phi-3.5-mini~\cite{Phi-3}\footlink{https://huggingface.co/microsoft/Phi-3.5-mini-instruct},
Qwen2.5 14B and 32B~\cite{Qwen25},
and CALM-3 22B~\cite{CALM3} from CyberAgent as generation models.
For document-level data, we use the \texttt{kaken} and \texttt{warp-html} subsets\footlink{https://gitlab.llm-jp.nii.ac.jp/datasets/llm-jp-corpus-v3/-/tree/main/ja/kaken}\footsep\footlink{https://gitlab.llm-jp.nii.ac.jp/datasets/llm-jp-corpus-v3/-/tree/main/ja/ja_warp_html/level2} of LLM-jp Corpus v3.
We use LLMs to generate summaries of these documents and paraphrases of JRC bodies and Wikipedia passages.
For word-level data, we use a dataset pairing Aozora Bunko novel titles with their readings\footlink{https://huggingface.co/datasets/hpprc/aozora-yomi}, synonym sets from Japanese WordNet~\cite{WNJA}, and the synonym dictionary of the Japanese morphological analyzer Sudachi~\cite{Sudachi}\footlink{https://github.com/WorksApplications/SudachiDict/tree/develop}.
We also use a dataset of estimated readings for Japanese Wikipedia article titles produced using MeCab~\cite{MeCab}, the IPA dictionary, and \texttt{mecab-ipadic-NEologd}~\cite{NEologd}\footlink{https://huggingface.co/datasets/hpprc/ihyoki}, which we refer to as ``Orthographic variants'' in Table~\ref{tab:contrastive-pretraining-datasets-v2}.
For sentence-level data, we use the SNOW T15 and T23 easy Japanese corpora~\cite{SNOW-T15,SNOW-T23}, collectively referred to as SNOW, and JWTD~\cite{JWTD}.

\begin{table*}[t]
\footnotesize
\centering
\tabcolsep 5pt
\begin{tabular}{lllcr}
\bhline
\tabH Source & Query & Positive & Synthetic & Examples\\
\bhline
\tabH Wikipedia & section title & 1 paragraph  & & 9,718,042 \\
Wikipedia & section title & 3 paragraphs & & 5,017,846\\
Wikipedia summary & section title & summary & & 1,063,924\\
\hline
\tabH MQA & question & answer & & 25,152,582\\
\hline
\tabH CC News & title & body & & 1,659,944\\
CC News topic & random sentence & sentence in same article & & 822,938\\
\hline
\tabH JRC & section title & body & & 64,738\\
JRC & title & paraphrased body & \checkmark & 1,219,273\\
JRC & original body & paraphrased body & \checkmark & 1,219,273\\
\hline
\tabH Kaken & title & body & & 5,303,408\\
Kaken & title & summary & \checkmark & 14,937,345\\
Kaken & body & summary & \checkmark & 14,937,345\\
\hline
\tabH Warp-HTML & title & body & & 1,058,092\\
Warp-HTML & title & summary & \checkmark & 10,955,338\\
Warp-HTML & body & summary  & \checkmark & 10,955,338\\
\hline
\tabH Aozora Bunko & novel title & reading & & 16,319\\
Japanese WordNet & word & synonym & & 16,504\\
Sudachi dictionary & dictionary entry & reading &  & 62,797\\
Orthographic variants & word & reading / kana &  & 2,496,799\\
\hline
\tabH SNOW & original sentence & simplified sentence & & 62,758\\
JWTD & original sentence & edited sentence & & 696,188\\
Wiki Atomic Edits & original sentence & edited sentence &  & 3,601,689\\
AutoWikiNLI & premise & entailment & \checkmark & 198,895\\
JSNLI & premise & entailment & \checkmark & 176,309\\
\hline
\tabH Wikipedia retrieval & question / query & passage & \checkmark & 23,394,737\\
Wikipedia retrieval & question / query & paraphrased passage & \checkmark & 42,247,260\\
\bhline
\multicolumn{4}{l}{\tabH Total after augmentation} & 177,055,681\\
\multicolumn{4}{l}{Additional examples for batching} & 809,023\\
\multicolumn{4}{l}{Total per epoch} & 177,864,704\\
\bhline
\end{tabular}
\caption{
Reconstructed counts for contrastive pre-training of Ruri v2. The MQA count includes both the original and shuffled answers. We correct the MQA count and the total in the Japanese article~\cite{RuriJNLP} based on the data preparation scripts and training logs.
}
\label{tab:contrastive-pretraining-datasets-v2}
\end{table*}

\subsubsection{Training Settings and Model Merging}
\label{sec:v1-v2-training-settings}

We use the same three Japanese BERT-based models for Ruri v1 and v2~\cite{BERT}.
Specifically,
the small model is based on \hf{line-corporation/line-distilbert-base-japanese},
the base model on \hf{tohoku-nlp/bert-base-japanese-v3},
and the large model on \hf{tohoku-nlp/bert-large-japanese-v2}.

We use a contrastive loss based on GTE~\cite{GTE}.
Given a batch of positive pairs
\[
B = \{(q_1, d_1), (q_2, d_2), \dots, (q_n, d_n)\},
\]
the in-batch loss used in Ruri v2 and v3 is
\begin{equation}
L = -\frac{1}{n} \sum_{i=1}^{n} \log \frac{e^{s(q_i, d_i)/\tau}}{Z_i},
\label{eq:loss}
\end{equation}
\begin{equation}
\begin{aligned}
Z_i ={}& \sum_{j} e^{s(q_i, d_j)/\tau}
  + \sum_{j \ne i} e^{s(q_i, q_j)/\tau} \\
  &+ \sum_{j \ne i} e^{s(q_j, d_i)/\tau}
  + \sum_{j \ne i} e^{s(d_j, d_i)/\tau}.
\end{aligned}
\label{eq:partition}
\end{equation}
Here, $s$ denotes cosine similarity and $\tau$ is the temperature.
The positive pair $(q_i,d_i)$ occurs only once in $Z_i$. We exclude the diagonal of the passage--query similarity matrix as well as those of the query--query and passage--passage matrices.
For Ruri v1, we additionally use a negative example for each pair as shown in Table~\ref{tab:contrastive-pretraining-datasets-v1}.
The temperature parameter is known to have a large effect in contrastive learning~\cite{AlignmentUniformity,OnIsotropySRL}; following previous work~\cite{E5,GTE}, we set it to 0.01.
We perform distributed training with multiple GPUs using DeepSpeed ZeRO 2~\cite{DeepSpeed}.
For the small model, we use four NVIDIA RTX A6000 GPUs; for the base and large models, we use four NVIDIA A100 80GB GPUs.

\para{Prefix}
Following previous studies~\cite{E5,mE5,GTE,BGE,Mistral-E5}, we distinguish queries from passages by adding the Japanese equivalents of the prefixes \texttt{query:} and \texttt{passage:} to the input texts.

\para{Pooling}
We use the mean of the token representations in the last layer as the text embedding~\cite{E5,GTE,BGE}.
Some instruction-based models exclude the instruction tokens from mean pooling~\cite{NV-Embed,NV-Retriever}.
Since the prefixes used in Ruri v1 and v2 are short, we include them in mean pooling for simplicity.

\para{Mini-batch Construction}
Following GTE~\cite{GTE} and InstructOR~\cite{InstructOR}, we include only examples from the same dataset in a single batch.
This strategy is called task-homogeneous batching, or dataset-homogeneous batching.
It prevents the model from exploiting the dataset origin of each text and encourages it to learn the downstream objective of measuring semantic similarity or relevance.
It also has the practical advantage that datasets with different sequence lengths are less likely to be mixed in a batch, reducing padding and training time.
If the same sentence occurs twice in a mini-batch, a positive example may also be used as an in-batch negative.
We construct batches in advance and check for duplicates by exact string matching.
For v2, if either text has already appeared in the batch, we sample another pair from the same group.

\para{Hyperparameters}
Following GTE~\cite{GTE}, we set the batch size to 8,192, as that work reports only limited improvements with larger batch sizes.
As in E5, we freeze the positional embeddings\footlink{https://github.com/microsoft/unilm/issues/1120}.
Following SimLM~\cite{SimLM}\footlink{https://github.com/microsoft/unilm/blob/9c0f1ff7ca53431fe47d2637dfe253643d94185b/simlm/src/config.py\#L54} and E5, we do not use a pooler layer after the model output.
For data augmentation, we randomly shuffle the sentences in positive documents.
For Ruri v2, we include both the original and shuffled versions of the answers in MQA and the document bodies in CC News, JRC, Kaken, and Warp-HTML.
For the Wikipedia paragraph and retrieval pairs, we use only the shuffled version of each passage.
This gives 177,055,681 pairs from 160,436,299 source pairs\footnote{We reconstructed these counts using the subset sizes of \href{https://huggingface.co/datasets/hpprc/ruri-dataset-v2-pt/tree/654b924bdb5466cd2e69a1c13827fff442d89e96}{\texttt{hpprc/ruri-dataset-v2-pt}} as of November 12, 2024.}.
For parallel preprocessing, we divide the data into 11 groups and upsample each to a multiple of 16 batches.
The resulting 177,864,704 pairs correspond to the 21,712 updates recorded for each model size at a batch size of 8,192.
We use Konoha\footlink{https://github.com/himkt/konoha} for sentence splitting.
Other hyperparameters are shown in Table~\ref{tab:hyperparameters-pt}.

\para{Model Merging for Ruri v2}
\label{sec:model-merge}
For each model size, we independently pre-train one model on the v1 dataset and another on the v2 dataset.
Following previous studies on model merging~\cite{ModelSoup,TaskArithmetic}, we take the arithmetic mean of the parameters of the two models.
We use the resulting model as the initial model for fine-tuning Ruri v2.
Thus, the model pre-trained solely on the v2 dataset is used for comparison in our ablation study.

Model merging has also been employed in Qwen3 Embedding~\cite{ZhangQwenEmbedding}, which uses synthetic text pairs for weakly supervised training.
The two approaches differ in when and how the models are merged.
In Qwen3 Embedding, checkpoints saved during fine-tuning are combined by spherical linear interpolation.

\begin{table*}[t]
\tabcolsep 2pt
\centering
\begin{tabular}{l ccc ccc}
\bhline
\tabH  & \multicolumn{3}{c}{v1} & \multicolumn{3}{c}{v2}  \\
Size & Small & Base  & Large & Small & Base  & Large \\
\bhline
\tabH Learning rate & $1\times10^{-4}$ & $5\times10^{-5}$ & $3\times10^{-5}$ & $1\times10^{-4}$ & $5\times10^{-5}$ & $3\times10^{-5}$ \\
Context length & 256 & 256 & 192 & 256 & 256 & 256 \\
Batch size & 8,192 & 8,192 & 8,192 & 8,192 & 8,192 & 8,192 \\
Temperature & 0.01 & 0.01 & 0.01 & 0.01 & 0.01 & 0.01 \\
\#Hard negatives & 1 & 1 & 1 & 0 & 0 & 0 \\
\bhline
\end{tabular}
\caption{
Hyperparameters and settings used in v1/v2 contrastive pre-training.
}
\label{tab:hyperparameters-pt}
\end{table*}

\subsection{Training Japanese Rerankers}
\label{sec:reranker}

A dual encoder independently encodes a query and a document, whereas a cross-encoder takes the query and document as a single input and estimates their relevance.
The latter is often used to rerank the documents retrieved by the former.
The relevance scores can also be used to train a dual encoder by knowledge distillation~\cite{E5,SimLM}.

We developed Japanese rerankers for two purposes, i.e., filtering training data and distilling knowledge into Ruri v1~\cite{Ruri}.
Since only a limited amount of manually annotated Japanese retrieval data was available, we trained the rerankers in two stages.
In the first stage, we train on noisy datasets, including the synthetic datasets described in Section~\ref{sec:contrastive-pre-training}.
In the second stage, we fine-tune the model on smaller but higher-quality datasets.

\subsubsection{Training Data}

Table~\ref{tab:reranker-v1-datasets} shows the datasets used for training\footnote{
We do not use MMARCO~\cite{MMARCO}, a well-known multilingual retrieval dataset.
Although MMARCO is a translated version of MS MARCO~\cite{MSMARCO}, MS MARCO was originally released for non-commercial research purposes, which raises licensing concerns when releasing models under a license that permits commercial use.
In addition, the Japanese translations in MMARCO do not meet our quality requirements.
}.
For training, we use the Japanese portions of existing retrieval and QA datasets, including JSQuAD~\cite{JGLUE}, JaQuAD~\cite{JaQuAD}, JQaRA~\cite{JQaRA}, MKQA~\cite{MKQA}, Mr.~TyDi~\cite{MrTyDi}, and MIRACL~\cite{MIRACL}.
We also include AutoWikiQA, a dataset synthesized with Nemotron-4 340B~\cite{Nemotron}.
In addition, we use high-quality QA datasets collected from Japanese quiz websites and released under free licenses\footlink{https://huggingface.co/datasets/hpprc/quiz-works}\footsep\footlink{https://huggingface.co/datasets/hpprc/quiz-no-mori}.
We use the training split where available and otherwise use the available examples, with the exception of JQaRA described in Section~\ref{sec:eval-v1v2}.

\begin{table}[t]
\small
\centering
\begin{tabular}{lrr}
\bhline
\tabH Dataset & Stage 1 & Stage 2 \\
\bhline
\tabH JSQuAD & 212,352 & 0 \\
AutoWikiQA (Nemo) & 190,743 & 0\\
JaQuAD & 108,068 & 0\\
Quiz No Mori & 36,120 & 18,060\\
Quiz Works & 29,112 & 14,556\\
JQaRA & 16,260 & 8,130\\
MIRACL & 13,968 & 6,984\\
Mr. TyDi & 7,394 & 3,697\\
MKQA &  6,636 & 0\\
\hline
\tabH Total & 620,653 & 51,427\\
\bhline
\end{tabular}
\caption{
Datasets used for training the Ruri v1/v2 rerankers.
In the first stage, data augmentation such as sentence-order shuffling is applied to positive documents for some datasets, so the number of training examples can be larger than the original dataset size.
In the second stage, only examples without sentence-order shuffling are used so that the model is fine-tuned on natural text.
}
\label{tab:reranker-v1-datasets}
\end{table}

\para{Hard Negative Mining and False Negatives}
For each query, we need negative documents that are difficult to distinguish from the positive document.
However, documents ranked very highly by a retrieval model may themselves be relevant to the query.
We retrieve documents using BM25 and multilingual E5-large~\cite{mE5} and combine the two rankings by reciprocal rank fusion~\cite{RRF}.
We sample hard negatives from ranks 30 through 100 to avoid both false negatives near the top of the ranking and easy negatives further down the list.
For QA datasets with answer strings, we also exclude documents containing the answer.

For Japanese QA datasets other than Mr. TyDi and MIRACL, we use a random set of documents constructed by concatenating three consecutive paragraphs from Japanese Wikipedia, Wiktionary, and WikiBooks as the candidate document collection.
For Mr. TyDi and MIRACL, we use the predefined document collections as they are.

\para{Training Settings}
In the first stage, we apply data augmentation by randomly shuffling the sentence order of positive documents.
Because reranker training does not use in-batch negatives, we do not apply special mini-batch construction strategies such as task-homogeneous batching.
The context length is set to 256 in the first stage and 512 in the second stage, and the number of hard negatives is set to 63 in both stages.
We use cross-entropy loss, where the score of the positive document is maximized relative to the scores of the negative documents for each query.
The base models are the contrastively pre-trained models described in Section~\ref{sec:contrastive-pre-training}.
Other hyperparameters are shown in Table~\ref{tab:hyperparameters-reranker}.

\begin{table*}[t]
\small
\centering
\begin{tabular}{l@{\hspace{6ex}}ccc@{\hspace{8ex}}ccc}
\bhline
\tabH Training stage & \multicolumn{3}{c}{Stage 1} & \multicolumn{3}{c}{Stage 2} \\
Model size & Small & Base & Large & Small & Base & Large \\
\bhline
\tabH Learning rate & $1\times10^{-4}$ & $5\times10^{-5}$ & $3\times10^{-5}$ & $1\times10^{-5}$ & $5\times10^{-6}$ & $3\times10^{-6}$  \\
Max sequence length & 256 & 256 & 256 & 512 & 512 & 512 \\
Warmup ratio & 10\% & 10\% & 10\% & 10\% & 10\% & 10\% \\
Batch size & 512 & 512 & 512 & 64 & 64 & 64\\
\#Epochs & 1 & 1 & 1 & 1 & 1 & 1 \\
Weight decay & 0.01 & 0.01 & 0.01 & 0.01 & 0.01 & 0.01 \\
\#Hard negatives & 63 & 63 & 63 & 63 & 63 & 63 \\
Sentence-order shuffling & \checkmark & \checkmark & \checkmark & & & \\
\bhline
\end{tabular}
\caption{
Hyperparameters used for reranker training.
}
\label{tab:hyperparameters-reranker}
\end{table*}

\subsubsection{Reranker Evaluation}

\para{Settings}
We evaluate the rerankers on JQaRA~\cite{JQaRA}, JaCWIR~\cite{JaCWIR}, and MIRACL~\cite{MIRACL}.
JQaRA evaluates retrieval of documents useful for question answering.
JaCWIR is a diverse retrieval evaluation dataset based on web articles.
We use the official evaluation scripts for JQaRA\footlink{https://github.com/hotchpotch/JQaRA} and JaCWIR\footlink{https://github.com/hotchpotch/JaCWIR}.
For MIRACL, we use the Japanese development set and rerank the relevant passages and up to 300 mined negatives per query\footlink{https://github.com/oshizo/JapaneseEmbeddingEval}.
The evaluation metrics are nDCG@10~\cite{nDCG} for JQaRA, MAP@10 for JaCWIR, and micro-averaged Recall@30 for MIRACL.

\begin{table*}[t]
\footnotesize
\centering
\tabcolsep 3pt
\begin{tabular}{lrrccc}
\bhline
\tabH Model & \#Params. & Excl. Emb. & JQaRA & JaCWIR & MIRACL\\
\bhline
\tabH \hf{hotchpotch/japanese-reranker-cross-encoder-xsmall-v1} & 107M & 11M & 61.4 & 93.8 & 90.6 \\
\hf{hotchpotch/japanese-reranker-cross-encoder-small-v1} & 118M  & 22M & 62.5 & 93.9 & 92.2 \\
\hf{hotchpotch/japanese-reranker-cross-encoder-base-v1} & 111M  & 86M & 67.1 & 93.4 & 93.3 \\
\hf{hotchpotch/japanese-reranker-cross-encoder-large-v1} & 337M  & 304M & 71.0 & 93.6 & 91.5 \\
\hline
\tabH \hf{hotchpotch/japanese-bge-reranker-v2-m3-v1} & 568M & 312M & 69.2 & 93.7 & 94.7 \\
\hf{BAAI/bge-reranker-v2-m3} & 568M  & 312M & 67.3 & 93.4 & 94.9 \\
\hline
\tabH \hf{cl-nagoya/ruri-reranker-small} & 69M & 44M & 64.5 & 92.6 & 92.3 \\
\hf{cl-nagoya/ruri-reranker-base} & 111M  & 86M & 74.3 & 93.5 & 95.6 \\
\hf{cl-nagoya/ruri-reranker-large} & 337M  & 304M & \textbf{77.1} & \textbf{94.1} & \textbf{96.1} \\
\bhline
\end{tabular}
\caption{
Performance of the Ruri v1/v2 rerankers.
We use nDCG@10 for JQaRA, MAP@10 for JaCWIR, and Recall@30 for MIRACL.
Parameter counts are rounded to the nearest million, with and without the token embedding matrix (``Excl. Emb.'').
}
\label{tab:reranker-result}
\end{table*}

\para{Results}
Table~\ref{tab:reranker-result} compares representative multilingual and Japanese rerankers with the rerankers constructed in this work.
Ruri-Reranker large achieves the highest scores on all three datasets.
On JQaRA, Ruri-Reranker base also outperforms all the non-Ruri models in the table.

\para{Ablation Study}
Table~\ref{tab:reranker-ablation-stage} shows the results of training the reranker using only the first stage, only the second stage, or both stages.
For all three model sizes, training in both stages yields the highest scores on all three datasets, consistent with the results of \citet{JaColBERTv2.5}.
For example, the nDCG@10 of the large model on JQaRA is 75.8 and 70.5 when trained only in the first and second stages, respectively, and 77.1 when trained in both stages.

Table~\ref{tab:reranker-ablation-pt} shows the effect of initializing the reranker with a contrastively pre-trained model (Ruri-PT).
After two-stage training, this improves performance in eight of the nine comparisons.
The exception is the large model on JQaRA, for which nDCG@10 decreases slightly from 77.3 to 77.1.

\begin{table*}[t]
\small
\tabcolsep 4pt
\centering
\begin{tabular}{lcccc}
\bhline
\tabH Base model & Setting & JQaRA & JaCWIR & MIRACL\\
\bhline
\tabH \RuriPTSmall & Stage 1 only & 63.9 & 92.5 & 91.2 \\
\RuriPTSmall & Stage 2 only & 60.3 & 89.9 & 89.3 \\
\RuriPTSmall & 1 $\rightarrow$ 2 & \textbf{64.5} & \textbf{92.6} & \textbf{92.3} \\
\hline
\tabH \RuriPTBase & Stage 1 only & 72.9 & 92.4 & 94.2 \\
\RuriPTBase & Stage 2 only & 68.0 & 92.9 & 93.7 \\
\RuriPTBase & 1 $\rightarrow$ 2 & \textbf{74.3} & \textbf{93.5} & \textbf{95.6} \\
\hline
\tabH \RuriPTLarge & Stage 1 only & 75.8 & 93.4 & 95.4 \\
\RuriPTLarge & Stage 2 only & 70.5 & 90.8 & 93.2 \\
\RuriPTLarge & 1 $\rightarrow$ 2 & \textbf{77.1} & \textbf{94.1} & \textbf{96.1} \\
\bhline
\end{tabular}
\caption{
Reranker performance by training stage.
The evaluation datasets and metrics are the same as those in Table~\ref{tab:reranker-result}.
}
\label{tab:reranker-ablation-stage}
\end{table*}

\begin{table*}[t]
\small
\centering
\begin{tabular}{lcccc}
\bhline
\tabH Model & Training stage & JQaRA & JaCWIR & MIRACL\\
\bhline
\tabH $\text{BERT}_\text{small}$ & Stage 1 only & 63.7 & 89.4 & 90.4 \\
$\text{BERT}_\text{small}$ & 1 $\rightarrow$ 2 & 64.3 & 91.4 & 91.6 \\
\RuriPTSmall & Stage 1 only & 63.9 & 92.5 & 91.2 \\
\RuriPTSmall & 1 $\rightarrow$ 2 & \textbf{64.5} & \textbf{92.6} & \textbf{92.3} \\
\hline
\tabH $\text{BERT}_\text{base}$ & Stage 1 only & 71.8 & 89.3 & 93.9 \\
$\text{BERT}_\text{base}$ & 1 $\rightarrow$ 2 & 73.1 & 91.6 & 95.1 \\
\RuriPTBase & Stage 1 only & 72.9  & 92.4 & 94.2 \\
\RuriPTBase & 1 $\rightarrow$ 2 & \textbf{74.3} & \textbf{93.5} & \textbf{95.6}\\
\hline
\tabH $\text{BERT}_\text{large}$ & Stage 1 only & 76.1 & 92.2 & 95.2 \\
$\text{BERT}_\text{large}$ & 1 $\rightarrow$ 2 & \textbf{77.3} & 93.5 & 96.0 \\
\RuriPTLarge & Stage 1 only & 75.8 & 93.4 & 95.4 \\
\RuriPTLarge & 1 $\rightarrow$ 2 & 77.1 & \textbf{94.1} & \textbf{96.1} \\
\bhline
\end{tabular}
\caption{
Comparison of reranker performance with and without contrastive pre-training.
The evaluation metrics are the same as those in Table~\ref{tab:reranker-result}.
}
\label{tab:reranker-ablation-pt}
\end{table*}

\subsection{Fine-tuning and Evaluation}
\label{sec:v1v2-ft}

\para{Training Datasets}
Table~\ref{tab:fine-tuning-datasets} shows the datasets used for fine-tuning.
We use three NLI datasets in addition to the five retrieval and QA datasets from the second stage of reranker training.
For the NLI datasets, we use NU-SNLI\footlink{https://huggingface.co/datasets/cl-nagoya/nu-snli} and NU-MNLI\footlink{https://huggingface.co/datasets/cl-nagoya/nu-mnli}, which are Japanese translations of SNLI~\cite{SNLI} and MNLI~\cite{MNLI} produced using a Swallow-MX model fine-tuned for machine translation.
We also use JaNLI~\cite{JaNLI} so that the model can capture more subtle differences in meaning.

We use \RuriRerankerLarge{} to score the retrieval and QA examples for both versions.
We discard examples for which the score of the positive document is less than 0.8.
As data augmentation, we add shuffled versions of positive documents in addition to the original examples.
Compared with v1, the v2 fine-tuning dataset was rebuilt by repeatedly applying sentence-order shuffling to smaller retrieval/QA datasets to upsample them, so the number of examples differs between the two versions.
For the NLI datasets, we do not perform knowledge distillation, and the reranker is not used for scoring.
As in Section~\ref{sec:contrastive-pre-training}, we use task-homogeneous batching so that each batch contains only examples from the same dataset.

\begin{table}[t]
\footnotesize
\centering
\tabcolsep 3pt
\begin{tabular}{lrr}
\bhline
\tabH Dataset & v1 & v2\\
\bhline
\tabH Quiz No Mori & 31,232 & 24,576\\
Quiz Works & 26,624 & 16,384\\
JQaRA~\cite{JQaRA} & 13,824 & 24,576\\
MIRACL~\cite{MIRACL} & 12,800 & 32,768\\
Mr. TyDi~\cite{MrTyDi} & 7,168 & 24,576\\
\hline
\tabH NU-SNLI & 109,568 & 114,688\\
NU-MNLI & 77,824 & 81,920\\
JaNLI~\cite{JaNLI} & 13,824 & 8,192\\
\hline
\tabH Total & 292,864 & 327,680\\
\bhline
\end{tabular}
\caption{
Datasets used for v1/v2 fine-tuning on high-quality data.
For retrieval/QA datasets, relevance scores are computed with the reranker constructed in the previous section.
Examples whose positive-document score is lower than 0.8 are filtered out, and shuffled positive documents are added together with the original examples.
}
\label{tab:fine-tuning-datasets}
\end{table}

\para{Training Procedure}
We use the same prefixes and batching strategy as in contrastive pre-training.
For the v1 models, following \citet{JaColBERTv2.5}, we decouple the losses for knowledge distillation and contrastive learning.
Specifically, we use a knowledge-distillation loss for retrieval/QA examples and a contrastive loss for NLI examples.
During knowledge distillation, again following \citet{JaColBERTv2.5}, we apply min--max normalization to both the student scores, computed by cosine similarity between embeddings, and the teacher scores produced by the cross-encoder.
Let $D_q=\{d_1,\ldots,d_{|D_q|}\}$ be the candidate document set for query $q$, and let $t(q,d)$ and $s(q,d)$ denote the raw relevance scores produced by the teacher and student models, respectively.
For each $d \in D_q$, we normalize the teacher and student scores as follows:
\begin{equation}
\tilde{t}(q,d)
=
\frac{
t(q,d)-t_{\min}(q)
}{
t_{\max}(q)-t_{\min}(q)+\varepsilon
},
\end{equation}
\begin{equation}
\tilde{s}(q,d)
=
\frac{
s(q,d)-s_{\min}(q)
}{
s_{\max}(q)-s_{\min}(q)+\varepsilon
},
\end{equation}
where $t_{\min}(q)$ and $t_{\max}(q)$ are the minimum and maximum teacher scores in $D_q$, $s_{\min}(q)$ and $s_{\max}(q)$ are the corresponding student scores, and $\varepsilon$ is a small constant used to avoid division by zero.
This normalization reduces the scale mismatch between teacher and student scores within each query while preserving the relative order among candidate documents.
The maximum sequence length is 512, the batch size is 512, and the number of hard negatives is 15.
Other hyperparameters are shown in Table~\ref{tab:hyperparameters-ft}.
The filtering strategy based on reranker scores follows prior work on Japanese SPLADE~\cite{SPLADE}\footlink{https://secon.dev/entry/2024/10/23/080000-japanese-splade-tech-report/}.
In preliminary experiments on Ruri v2, retrieval performance tended to be higher when we omitted the distillation loss.
We therefore use the reranker only for filtering in v2 and fine-tune the model using the contrastive loss.
We exclude synthetic retrieval data from fine-tuning since including them tended to lower the overall score.
For each size, we average the parameters of three fine-tuned models to obtain the released Ruri v2 model.

\begin{table*}[t]
\small
\tabcolsep 3pt
\centering
\begin{tabular}{l ccc ccc}
\bhline
\tabH  & \multicolumn{3}{c}{v1 dataset} & \multicolumn{3}{c}{v2 dataset} \\
Size & Small & Base  & Large & Small & Base & Large \\
\bhline
\tabH Learning rate & $1\times10^{-5}$ & $5\times10^{-6}$ & $3\times10^{-6}$ & $1\times10^{-5}$ & $5\times10^{-6}$ & $3\times10^{-6}$ \\
Context length & 512 & 512 & 512 & 512 & 512 & 512 \\
Batch size & 512 & 512 & 512  & 512 & 512 & 512 \\
Temperature & 0.01 & 0.01 & 0.01 & 0.01 & 0.01 & 0.01 \\
\#Hard negatives & 15 & 15 & 15 & 15 & 15 & 15 \\
Knowledge distillation & \checkmark & \checkmark & \checkmark & & & \\
\bhline
\end{tabular}
\caption{
Hyperparameters and training settings used for v1/v2 fine-tuning.
}
\label{tab:hyperparameters-ft}
\end{table*}

\subsubsection{Evaluation}
\label{sec:eval-v1v2}

\para{Settings}
We evaluate Ruri v1 and v2 using JMTEB~\cite{JMTEB}, the Japanese version of the Massive Text Embedding Benchmark (MTEB)~\cite{MTEB}.
The version of JMTEB used in this study consists of 16 evaluation datasets covering classification, retrieval, semantic textual similarity (STS), reranking, clustering, and pair classification.
The retrieval tasks are JaGovFaqs-22k\footlink{https://huggingface.co/datasets/matsuxr/JaGovFaqs-22k}, JAQKET~\cite{JAQKET}, Mr.~TyDi~\cite{MrTyDi}, NLP Abstract--Introduction, NLP Title--Abstract, and NLP Title--Introduction.
The STS tasks are JSICK~\cite{JSICK} and JSTS~\cite{JGLUE}.
The classification tasks are Amazon Counterfactual, Amazon Review, MASSIVE Intent, and MASSIVE Scenario.
The reranking task is ESCI, the clustering tasks are Livedoor News and MewsC-16~\cite{EASE}\footlink{https://github.com/studio-ousia/ease/tree/main/downstreams/text-clustering/data/mewsc16}, and the pair classification task is the Japanese subset of PAWS-X~\cite{PAWS-X}.
We use the official implementation\footnote{
\url{https://github.com/sbintuitions/JMTEB/commit/1d17444dcf0579aac8352b9f817a18a59b9a5b67}
}.
For models such as Ruri and multilingual E5 that use input prefixes, we add the task-appropriate prefix during evaluation.

\para{Results}
Table~\ref{tab:main-result} shows the evaluation results.
The largest improvement from Ruri v1 to v2 is observed for the small model.
Its average score increases from 71.53 to 73.30, which is comparable to that of Ruri v1 large (73.31).
Ruri v2 large achieves the highest average score in Table~\ref{tab:main-result}, exceeding that of OpenAI's \texttt{text-embedding-3-large} by 0.50 points.

Table~\ref{tab:retrieval-result} shows the results for each retrieval dataset.
Among the six retrieval tasks in JMTEB, JaGovFaqs-22k, JAQKET, and Mr.~TyDi are standard QA or retrieval tasks.
The three NLP Journal tasks retrieve abstracts or introductions from paper titles, or introductions from abstracts.
Ruri v2 large outperforms \texttt{text-embedding-3-large} on JaGovFaqs-22k, JAQKET, and Mr.~TyDi\footnote{
We used JQaRA to train the reranker and to fine-tune the embedding models.
Since JQaRA shares questions with JAQKET, we used only the \texttt{dev} and \texttt{unused} splits of JQaRA for training~\cite{Ruri}.
}.
On the other hand, the order is reversed on all three NLP Journal datasets.
The difference is particularly large when retrieving introductions, which are often longer than the 512 tokens that Ruri v1 and v2 can process.

\begin{table*}[t]
\small
\centering
\begin{tabular}{lrccccccc}
\bhline
\tabH Model & \#Params. & Retrieval & STS & Class. & Reranking & Clustering & Pair. & Avg. \\
\bhline
\tabH \hf{cl-nagoya/sup-simcse-ja-base} & 111M & 49.64 & 82.05 & 73.47 & 91.83 & 51.79 & 62.57 & 63.36\\
\hf{cl-nagoya/sup-simcse-ja-large} & 337M & 37.62 & 83.18 & 73.73 & 91.48 & 50.56 & 62.51 & 58.88\\
\hf{cl-nagoya/unsup-simcse-ja-base} & 111M & 40.23 & 78.72 & 73.07 & 91.16 & 44.77 & 62.44 & 58.39\\
\hf{cl-nagoya/unsup-simcse-ja-large} & 337M & 40.53 & 80.56 & 74.66 & 90.95 & 48.41 & 62.49 & 59.58\\
\hf{pkshatech/GLuCoSE-base-ja} & 133M & 59.02 & 78.71 & 76.82 & 91.90 & 49.78 & 66.39 & 67.29\\
\hf{pkshatech/GLuCoSE-base-ja-v2} & 133M & 73.36 & 82.96 & 74.21 & 93.01 & 48.65 & 62.37 & 72.23\\
\hline
\tabH \hf{sentence-transformers/LaBSE} & 472M & 40.12 & 76.56 & 72.66 & 91.63 & 44.88 & 62.33 & 58.01\\
\hf{intfloat/multilingual-e5-small} & 118M & 67.27 & 80.07 & 67.62 & 93.03 & 46.91 & 62.19 & 67.71\\
\hf{intfloat/multilingual-e5-base} & 278M & 68.21 & 79.84 & 69.30 & 92.85 & 48.26 & 62.26 & 68.61 \\
\hf{intfloat/multilingual-e5-large} & 560M & 70.98 & 79.70 & 72.89 & 92.96 & 51.24 & 62.15 & 70.90\\
\hline
\tabH OpenAI/text-embedding-ada-002 & - & 64.38 & 79.02 & 69.75 & 93.04 & 48.30 & 62.40 & 67.21 \\
OpenAI/text-embedding-3-small & - & 66.39 & 79.46 & 73.06 & 92.92 & 51.06 & 62.27 & 69.18 \\
OpenAI/text-embedding-3-large & - & 74.48 & 82.52 & 77.58 & 93.58 & 53.32 & 62.35 & 74.05 \\
\hline
\tabH \hf{cl-nagoya/ruri-small} & 68M & 69.41 & 82.79 & 76.22 & 93.00 & 51.19 & 62.11 & 71.53\\
\hf{cl-nagoya/ruri-base} & 111M & 69.82 & 82.87 & 75.58 & 92.91 & 54.16 & 62.38 & 71.91\\
\hf{cl-nagoya/ruri-large} & 337M & 73.02 & 83.13 & 77.43 & 92.99 & 51.82 & 62.29 & 73.31\\
\hline
\tabH \hf{cl-nagoya/ruri-small-v2} & 68M & 73.94 & 82.91 & 76.17 & 93.20 & 51.58 & 62.32 & 73.30\\
\hf{cl-nagoya/ruri-base-v2} & 111M & 72.33 & 83.03 & 75.34 & 93.17 & 51.38 & 62.35 & 72.48\\
\hf{cl-nagoya/ruri-large-v2} & 337M & 76.34 & 83.17 & 77.18 & 93.21 & 52.14 & 62.27 & \textbf{74.55}\\
\bhline
\end{tabular}
\caption{
Evaluation results on JMTEB for Ruri v1 and v2.
``\#Params.'' indicates the number of model parameters.
``Retrieval'' is the average over six retrieval datasets, ``STS'' over two STS datasets, ``Class.'' over four classification datasets, ``Reranking'' over one reranking dataset, ``Clustering'' over two clustering datasets, and ``Pair.'' over one pair classification dataset.
``Avg.'' is the average over all 16 datasets.
}
\label{tab:main-result}
\end{table*}

\begin{table*}[t]
\small
\tabcolsep 4.5pt
\centering
\begin{tabular}{lccccccc}
\bhline
\tabH \multirow{2}{*}{Model} & \multirow{2}{*}{JaGovFaqs} & \multirow{2}{*}{JAQKET} & \multirow{2}{*}{Mr. TyDi} & \multicolumn{3}{c}{NLP Journal} & \multirow{2}{*}{Avg.} \\
 &  &  &  & Abst.--Intro. & Title--Abst. & Title--Intro. &  \\
\bhline
\tabH \hf{pkshatech/GLuCoSE-base-ja} & 63.88 & 39.82 & 30.28 & 78.26 & 82.06 & 59.82 & 59.02\\
\hf{pkshatech/GLuCoSE-base-ja-v2} & 69.79 & \textbf{67.29} & 41.86 & 90.29 & 95.11 & 75.80 & 73.36\\
\hline
\tabH \hf{intfloat/multilingual-e5-small} & 64.11 & 49.97 & 36.05 & 85.21 & 95.26 & 72.99 & 67.27\\
\hf{intfloat/multilingual-e5-base} & 65.34 & 50.67 & 38.38 & 87.10 & 94.73 & 73.05 & 68.21 \\
\hf{intfloat/multilingual-e5-large} & 70.30 & 58.78 & 43.63 & 86.00 & 94.70 & 72.48 & 70.98 \\
\hline
\tabH OpenAI/text-embedding-ada-002 & 61.02 & 42.56 & 14.51 & 94.99 & 91.23 & 81.98 & 64.38\\
OpenAI/text-embedding-3-small & 64.02 & 33.94 & 20.03 & 98.47 & 91.70 & 90.17 & 66.39\\
OpenAI/text-embedding-3-large & 72.41 & 48.21 & 34.88 & \textbf{99.33} & 96.55 & \textbf{95.47} & 74.48\\
\hline
\tabH \hf{cl-nagoya/ruri-small} & 73.65 & 48.44 & 33.43 & 87.69 & 97.17 & 76.09 & 69.41\\
\hf{cl-nagoya/ruri-base} & 74.56 & 50.12 & 35.45 & 86.89 & 96.57 & 75.31 & 69.82\\
\hf{cl-nagoya/ruri-large} & 76.68 & 61.74 & 38.03 & 87.12 & 96.58 & 77.97 & 73.02\\
\hline
\tabH \hf{cl-nagoya/ruri-small-v2} & 74.32 & 62.36 & 42.47 & 89.56 & \textbf{98.10} & 76.86 & 73.94\\
\hf{cl-nagoya/ruri-base-v2} & 76.29 & 56.98 & 40.90 & 84.20 & 97.33 & 78.29 & 72.33\\
\hf{cl-nagoya/ruri-large-v2} & \textbf{78.11} & 65.55 & \textbf{46.58} & 89.27 & 97.78 & 80.74 & \textbf{76.34}\\
\bhline
\end{tabular}
\caption{
Evaluation results on individual retrieval tasks for Ruri v1 and v2.
We use nDCG@10 as the evaluation metric for all tasks.
}
\label{tab:retrieval-result}
\end{table*}

\subsubsection{Ablation Studies}

We investigate the effects of synthetic retrieval data, contrastive pre-training, and model merging.

\begin{table*}[t]
\small
\centering
\begin{tabular}{lccccccc}
\bhline
\tabH Model & Retrieval & STS & Class. & Reranking & Clustering & Pair. & Avg. \\
\bhline
\tabH \RuriPTLarge & \textbf{71.48} & 82.06 & 76.12 & \textbf{92.75} & \textbf{53.41} & 62.27 & \textbf{72.46}\\
\RuriPTLarge{} w/o synthetic retrieval data & 68.08 & \textbf{82.32} & \textbf{76.42} & 92.66 & 51.98 & \textbf{62.29} & 71.11\\
\bhline
\end{tabular}
\caption{
JMTEB performance of the contrastively pre-trained large model (before fine-tuning) with and without synthetic retrieval datasets.
}
\label{tab:ablation-synthesized-dataset}
\end{table*}

\begin{table*}[t]
\small
\centering
\begin{tabular}{lccccccc}
\bhline
\tabH Model & Retrieval & STS & Class. & Reranking & Clustering & Pair. & Avg. \\
\bhline
\tabH \RuriPTSmall & 67.39 & 81.41 & 75.41 & 92.98 & 51.13 & 62.44 & 70.41\\
\hf{cl-nagoya/ruri-small} w/o pre-training & 56.62 & 82.45 & 77.30 & 92.01 & 47.77 & 62.42 & 66.49\\
\hf{cl-nagoya/ruri-small} & 69.41 & 82.79 & 76.22 & 93.00 & 51.19 & 62.11 & \textbf{71.53}\\
\hline
\tabH \RuriPTBase & 68.18 & 81.81 & 74.56 & 92.82 & 53.35 & 62.33 & 70.80\\
\hf{cl-nagoya/ruri-base} w/o pre-training & 52.99 & 81.95 & 76.19 & 91.60 & 51.85 & 62.20 & 65.25\\
\hf{cl-nagoya/ruri-base} & 69.82 & 82.87 & 75.58 & 92.91 & 54.16 & 62.38 & \textbf{71.91}\\
\hline
\tabH \RuriPTLarge & 71.48 & 82.06 & 76.12 & 92.75 & 53.41 & 62.27 & 72.46\\
\hf{cl-nagoya/ruri-large} w/o pre-training & 57.84 & 83.66 & 76.50 & 91.51 & 49.56 & 62.35 & 67.09\\
\hf{cl-nagoya/ruri-large} & 73.02 & 83.13 & 77.43 & 92.99 & 51.82 & 62.29 & \textbf{73.31}\\
\bhline
\end{tabular}
\caption{
Evaluation results with and without contrastive pre-training.
``w/o pre-training'' indicates models trained only through supervised fine-tuning without contrastive pre-training.
}
\label{tab:ablation-pre-training}
\end{table*}

\begin{table*}[t]
\small
\centering
\tabcolsep 7pt
\begin{tabular}{llcc}
\bhline
\tabH Model size & Setting & Retrieval Avg. & Overall Avg. \\
\bhline
\tabH Small & v1 dataset only & 67.39 & 70.41 \\
Small & v2 dataset only & 68.16 & 70.43\\
Small & merged model & \textbf{70.58} & \textbf{71.43} \\
\hline
\tabH Base & v1 dataset only & 68.18 & 70.80 \\
Base & v2 dataset only & 67.69 & 70.25 \\
Base & merged model & \textbf{69.58} & \textbf{71.39} \\
\hline
\tabH Large & v1 dataset only & 71.48 & 72.46\\
Large & v2 dataset only & 69.58 & 71.50 \\
Large & merged model & \textbf{73.40} & \textbf{73.32} \\
\bhline
\end{tabular}
\caption{
JMTEB scores before fine-tuning. For the v1 base model, we use the scores of \RuriPTBase{} reported in Table~\ref{tab:ablation-pre-training} and \citet{Ruri}, correcting the fine-tuned scores listed in \citet{RuriJNLP}.
}
\label{tab:ablation-dataset-v1-v2}
\end{table*}

Table~\ref{tab:ablation-synthesized-dataset} shows the performance of the large pre-trained model on JMTEB with and without synthetic retrieval datasets.
Using synthetic retrieval data improves the average retrieval score from 68.08 to 71.48, although it slightly decreases the scores on STS and classification.

Table~\ref{tab:ablation-pre-training} compares models with and without contrastive pre-training under the same supervised fine-tuning setup.
For all three model sizes, contrastive pre-training improves the average retrieval score by more than 12 points.

Finally, Table~\ref{tab:ablation-dataset-v1-v2} compares models trained on the v1 dataset, models trained on the v2 dataset, and models obtained by merging the two.
For the small model, switching from the v1 to the v2 dataset changes the average score only slightly, from 70.41 to 70.43.
For the large model, the score decreases from 72.46 to 71.50.
For all three sizes, merging the two models gives higher average scores than pre-training on either dataset alone.
In particular, the merged large model achieves a retrieval score of 73.40, compared with 71.48 and 69.58 for the individual models.

\section{Ruri v3}
\label{sec:ruri-v3}

\subsection{Base Models}

As shown in Section~\ref{sec:eval-v1v2}, Ruri v1 and v2 performed relatively poorly on tasks involving long documents.
The Japanese BERT models used for Ruri v1 and v2 accept at most 512 tokens.
In addition, their tokenizers require an external word segmenter such as MeCab~\cite{MeCab}.

For Ruri v3, we use ModernBERT-Ja~\cite{modernbert-ja}, a Japanese version of ModernBERT~\cite{ModernBERT} developed by SB Intuitions.
ModernBERT employs rotary position embeddings~\cite{RoPE} and alternates global and local attention layers.
ModernBERT-Ja accepts up to 8,192 tokens and uses a SentencePiece tokenizer with a vocabulary of 102,400 entries, which eliminates the need for an external word segmenter.

We develop four models corresponding to the four sizes of ModernBERT-Ja, i.e., 30M, 70M, 130M, and 310M.
The first three base models were pre-trained on approximately 4.39 trillion tokens of Japanese and English text and the last on approximately 4.09 trillion tokens.

\subsection{Contrastive Pre-training}

\subsubsection{Dataset}

Table~\ref{tab:contrastive-pretraining-datasets-v3} shows the datasets used for contrastive pre-training of the v3 models.
We estimate that the combined dataset contains approximately 216 million pairs, of which more than 100 million are synthetic.

\para{Synthetic Data from Japanese Documents}
As shown in Table~\ref{tab:ablation-dataset-v1-v2}, increasing the number of examples generated from a limited number of sources did not consistently improve performance.
For Ruri v3, we therefore reduce the number of synthetic examples derived from Wikipedia, Kaken, and Warp-HTML.
We also generate a new type of text pair by converting a Wikipedia section into a bulleted list using an LLM and pairing the list with the section title.

\para{Use of Translated Data}
To cover a wider range of domains and tasks, we also translate existing English datasets into Japanese.
Specifically, we sample examples from an English text embedding training dataset released on Hugging Face\footlink{https://huggingface.co/datasets/sentence-transformers/embedding-training-data}, including retrieval/QA examples, title--document pairs, document--summary pairs, NLI examples, paraphrase pairs, and other related-text pairs.
We translate both texts in each pair using Sarashina 2.2 3B from SB Intuitions\footlink{https://huggingface.co/sbintuitions/sarashina2.2-3b-instruct-v0.1}, which is pre-trained on a large Japanese--English corpus.
In total, we obtain 60.3 million translated pairs.

\para{Adding Datasets Derived from Web Corpora}
The v1 and v2 datasets were biased toward Wikipedia-derived text.
To reduce this bias, we sample data from FineWeb2 Edu Japanese~\cite{yuichi2025fineweb-2-edu-japanese}, a high-quality Japanese web corpus, and use LLMs to generate search queries and document titles from the sampled documents.
We refer to this dataset as FineWeb2 Edu QA.
It contains approximately 43.6 million synthetic examples.

\para{Adding a Pseudo-QA Dataset}
We also use the questions and search queries generated from Wikipedia passages as prompts to generate answers.
In this case, we pair each query with the generated answer instead of the original passage.
We use DeepSeek-R1-Distill-Qwen-32B-Japanese from CyberAgent~\cite{cyberagent-deepseek-r1-distill-qwen-32b-japanese} as the generation model.
This process yields approximately 2.4 million examples.

\newcommand{\ruriTableStyle}{%
  \small
  \setlength{\abovecaptionskip}{5pt}%
  \renewcommand{\arraystretch}{1.0}%
}
\begin{table*}[!tbp]
\ruriTableStyle
\centering
\tabcolsep 4pt
\begin{tabular}{lllccr}
\bhline
\tabH Source & Query & Positive & Synthetic & Prefix category & Examples\\
\bhline
\tabH FineWeb2 Edu QA & search query / title & document & \checkmark & Retrieval/QA & 43,629,267 \\
Pseudo-QA dataset & search query & answer & \checkmark & Retrieval/QA & 2,396,417 \\
Wikipedia retrieval & search query & document & \checkmark & Retrieval/QA & 23,394,737 \\
\hline
\tabH Wikipedia & section title & 1 paragraph / 3 paragraphs & & Retrieval/QA & 29,471,776 \\
Wikipedia summary & section title & summary & & Retrieval/QA & 3,191,772 \\
Wikipedia bullet list & section title & bullet-list text & \checkmark & Retrieval/QA & 3,394,390 \\
\hline
\tabH MQA & question & answer & & Retrieval/QA & 25,152,582 \\
Kaken & title & body & & Retrieval/QA & 7,955,112 \\
Warp-HTML & title & body & & Retrieval/QA & 1,587,138 \\
\hline
\tabH CC News & title & body & & Retrieval/QA & 2,489,916 \\
CC News topic & random sentence & sentence in same article & & Topic & 4,080,009 \\
\hline
\tabH JRC & section title & body & & Retrieval/QA & 97,107 \\
JRC & title & paraphrased body & \checkmark & Retrieval/QA & 1,219,273 \\
\hline
\tabH Aozora Bunko & novel title & reading & & Semantic & 16,319\\
Japanese WordNet & word & synonym & & Semantic & 16,504\\
Sudachi dictionary & dictionary entry & reading & & Semantic & 62,797\\
\href{https://huggingface.co/datasets/hpprc/ihyoki}{Orthographic variants} & word & reading / kana & & Semantic & 2,496,799\\
\hline
\tabH SNOW & original sentence & simplified sentence & & Semantic & 62,758\\
JWTD & original sentence & edited sentence & & Semantic & 696,188\\
Wiki Atomic Edits & original sentence & edited sentence & & Semantic & 3,601,689 \\
AutoWikiNLI & premise & entailment & \checkmark & Semantic & 198,895\\
JSNLI & premise & entailment & \checkmark & Semantic & 176,309\\
\hline
\tabH Retrieval/QA (translated) & search query & document & \checkmark & Retrieval/QA & 11,543,237 \\
Title--document (translated) & title & document & \checkmark & Retrieval/QA & 14,774,297 \\
Summarization (translated) & text & summary & \checkmark & Retrieval/QA & 855,994 \\
NLI (translated) & premise & entailment & \checkmark & Semantic & 356,790 \\
Paraphrase (translated) & text & paraphrase & \checkmark & Semantic & 6,163,027 \\
Related text (translated) & text & related text & \checkmark & Topic & 26,619,525 \\
\bhline
\tabH Total & & & & & 215,700,624\\
\bhline
\end{tabular}
\caption{
Reconstructed counts for Ruri v3 before sampling. We count each subset once, revising the translated retrieval/QA and paraphrase counts in \citet{RuriJNLP}. The \href{https://huggingface.co/datasets/hpprc/ruri-dataset-v3-pt}{released data} contain 213,360,570 pairs. The total also includes 2,340,054 translated \href{https://aclanthology.org/2021.tacl-1.65/}{PAQ} pairs.
}
\label{tab:contrastive-pretraining-datasets-v3}
\end{table*}

\begin{table}[!t]
\ruriTableStyle
\centering
\tabcolsep 2pt
\begin{tabular}{lcccc}
\bhline
\tabH Size & 30M & 70M & 130M & 310M \\
\bhline
\tabH Learning rate & $1\times10^{-4}$ & $5\times10^{-5}$ & $3\times10^{-5}$ & $1\times10^{-5}$ \\
Context length & 512 & 512 & 512 & 512 \\
Batch size & 8,192 & 8,192 & 8,192 & 8,192\\
Temperature & 0.01 & 0.01 & 0.01 & 0.01 \\
\bhline
\end{tabular}
\caption{
Hyperparameters and settings used in v3 contrastive pre-training.
}
\label{tab:hyperparameters-pt-v3}
\end{table}

\subsubsection{Training Settings}

We use the contrastive loss in Equation~\ref{eq:loss} and mean pooling as in Ruri v2.
As shown in Table~\ref{tab:hyperparameters-pt-v3}, we set the maximum sequence length for contrastive pre-training to 512 tokens for all four models, compared with 192 or 256 tokens for Ruri v1 and v2.
We use FlashAttention~\cite{FA2} and sliding-window attention to reduce memory usage.
For each size, we average the parameters of three contrastively pre-trained models obtained with different data mixtures.
Table~\ref{tab:contrastive-pretraining-datasets-v3} gives the size of the data pool before sampling for individual runs.

\para{Prefixes}
For Ruri v1 and v2, we distinguished only between queries and passages.
However, the similarity we wish to capture differs even among tasks in which the two input texts play the same role.
For example, two sentences on the same topic may belong to the same cluster even if they have different meanings.
Previous studies have also reported that the degree of isotropy suitable for text embeddings differs across tasks~\cite{AnisotropyClustering,tsukagoshi-sasano-2025-redundancy,takeshita-etal-2025-randomly}.

We therefore use the following four settings for Ruri v3.
For retrieval and QA, we prepend different Japanese prefixes to queries and documents.
For classification and clustering, we prepend a common prefix indicating the topic of the text.
For STS, we do not add a prefix.
Table~\ref{tab:contrastive-pretraining-datasets-v3} indicates which setting we use for each dataset.

\begin{table}[b]
\ruriTableStyle
\centering
\tabcolsep 3pt
\begin{tabular}{@{}ccccc@{}}
\bhline
\tabH Min. pos. & Max. neg. & JQaRA & JaCWIR & MIRACL \\
score & score & nDCG@10 & MAP@10 & Recall@30 \\
\bhline
\tabH 0.7 & 0.3 & 73.1 & 94.7 & 97.2 \\
0.7 & 0.5 & 76.4 & 94.8 & 97.3 \\
0.7 & 0.7 & 78.6 & 94.7 & \textbf{97.4} \\
0.5 & 0.5 & 79.7 & \textbf{95.4} & 97.2 \\
\textbf{0.3} & \textbf{0.7} & \textbf{86.0} & 95.2 & \textbf{97.4}\\
\bhline
\end{tabular}
\caption{
Reranker performance when varying the minimum score for positive examples and the maximum score for negative examples.
The evaluation metrics are the same as those in Table~\ref{tab:reranker-result}.
}
\label{tab:reranker-threshold-results}
\end{table}

\setlength{\dbltextfloatsep}{10pt plus 2pt minus 2pt}
\setlength{\textfloatsep}{10pt plus 2pt minus 2pt}
\subsection{Constructing the v3 Reranker}
\label{sec:ruri-v3-reranker}

We first train a preliminary reranker, referred to as the preview model, to help filter the training data for the final reranker.
We initialize it with \RuriPTThirdLarge{} and train it using only the second-stage data in Table~\ref{tab:reranker-v1-datasets}.

\begin{table}[b]
\ruriTableStyle
\centering
\begin{tabular}{lr}
\bhline
\tabH Dataset & Examples \\
\bhline
\tabH Quiz No Mori & 37,437\\
Quiz Works & 30,623\\
JSQuAD~\cite{JGLUE} & 61,637\\
JaQuAD~\cite{JaQuAD} & 31,226\\
AutoWikiQA (Nemo) & 154,917\\
\hline
\tabH MKQA~\cite{MKQA} & 24,112\\
JQaRA~\cite{JQaRA} & 15,612\\
MIRACL~\cite{MIRACL} & 20,724\\
Mr. TyDi~\cite{MrTyDi} & 14,560\\
\hline
\tabH Total & 390,848\\
\bhline
\end{tabular}
\caption{
Datasets used for training the v3 reranker.
}
\label{tab:reranker-v3-datasets}
\end{table}

\begin{table*}[t]
\ruriTableStyle
\centering
\tabcolsep 6pt
\begin{tabular}{lrrccc}
\bhline
\tabH Model & \#Params. & Excl. Emb. & JQaRA & JaCWIR & MIRACL\\
\bhline
\tabH \hf{hotchpotch/japanese-reranker-cross-encoder-xsmall-v1} & 107M & 11M & 61.4 & 93.8 & 90.6 \\
\hf{hotchpotch/japanese-reranker-cross-encoder-small-v1} & 118M  & 22M & 62.5 & 93.9 & 92.2 \\
\hf{hotchpotch/japanese-reranker-cross-encoder-base-v1} & 111M  & 86M & 67.1 & 93.4 & 93.3 \\
\hf{hotchpotch/japanese-reranker-cross-encoder-large-v1} & 337M  & 304M & 71.0 & 93.6 & 91.5 \\
\hline
\tabH \hf{hotchpotch/japanese-bge-reranker-v2-m3-v1} & 568M & 312M & 69.2 & 93.7 & 94.7 \\
\hf{BAAI/bge-reranker-v2-m3} & 568M  & 312M & 67.3 & 93.4 & 94.9 \\
\hf{Alibaba-NLP/gte-multilingual-reranker-base} & 306M & 114M & 62.0 & 89.2 & 93.2 \\
\hline
\tabH \hf{cl-nagoya/ruri-reranker-small} & 69M & 44M & 64.5 & 92.6 & 92.3 \\
\hf{cl-nagoya/ruri-reranker-base} & 111M  & 86M & 74.3 & 93.5 & 95.6 \\
\hf{cl-nagoya/ruri-reranker-large} & 337M  & 304M & 77.1 & 94.1 & 96.1 \\
\hline
\tabH \hf{cl-nagoya/ruri-v3-reranker-310m-preview} & 315M & 237M & 78.9 & 94.8 & 97.2\\
\hf{cl-nagoya/ruri-v3-reranker-310m} & 315M & 237M & \textbf{86.9} & \textbf{95.4} & \textbf{97.3} \\
\bhline
\end{tabular}
\caption{
Performance of the Ruri v3 reranker.
The evaluation metrics are the same as those in Table~\ref{tab:reranker-result}.
}
\label{tab:reranker-result-v3}
\end{table*}

\para{Relevance Scoring of Existing Datasets}
A query and its answer may be incorrectly paired, and a document retrieved as a hard negative may in fact contain the answer.
To identify such examples, we score each query--document pair using five rerankers\footnote{
\url{https://huggingface.co/datasets/hpprc/reranker-scores}
}.
In addition to \hf{cl-nagoya/ruri-v3-reranker-310m-preview}, we use
\hf{BAAI/bge-reranker-v2-m3}, \hf{Alibaba-NLP/gte-multilingual-reranker-base}, \hf{cl-nagoya/ruri-reranker-large}, and \hf{hotchpotch/japanese-reranker-cross-encoder-large-v1}.

Let $z_m(q,d)$ denote the logit of reranker $m$ for query $q$ and document $d$.
We average the five scores as follows:
\begin{equation}
 r(q,d)=\frac{1}{5}\sum_{m=1}^{5}\sigma\bigl(z_m(q,d)\bigr),
\end{equation}
where $\sigma$ denotes the sigmoid function.
We use this mean directly, without the min--max normalization used for distillation in Ruri v1.

\para{Filtering Thresholds}
Table~\ref{tab:reranker-threshold-results} shows how the thresholds for retaining positive and negative examples affect reranker performance.
On JQaRA, lowering the minimum score for positives from 0.7 to 0.3 and raising the maximum score for negatives from 0.3 to 0.7 improves nDCG@10 from 73.1 to 86.0.
On JaCWIR, the highest MAP@10 is obtained when both thresholds are 0.5.
Recall@30 on MIRACL varies by only 0.2 points across the five settings.
One possible explanation is that strict thresholds remove hard negatives along with mislabeled examples.
We retain positive examples with scores of at least 0.3 and negative examples with scores of at most 0.7.

\begin{table}[!t]
\ruriTableStyle
\centering
\tabcolsep 6pt
\begin{tabular}{lcr}
\bhline
\tabH Dataset & Prefix & Examples \\
\bhline
\tabH Quiz No Mori & Retrieval/QA & 37,437 \\
Quiz Works & Retrieval/QA & 30,631 \\
JSQuAD & Retrieval/QA & 61,659\\
JaQuAD & Retrieval/QA & 31,253\\
AutoWikiQA (Nemo) & Retrieval/QA & 154,956 \\
\hline
\tabH MKQA & Retrieval/QA & 151,550 \\
JQaRA & Retrieval/QA & 97,575 \\
MIRACL & Retrieval/QA & 129,525 \\
Mr. TyDi & Retrieval/QA & 91,000 \\
\hline
\tabH NU-SNLI & Semantic & 129,717\\
NU-MNLI & Semantic & 79,192\\
JaNLI & Semantic & 13,520\\
\hline
\tabH Total & & 1,008,015\\
\bhline
\end{tabular}
\caption{
Ruri v3 fine-tuning data after upsampling. The \href{https://huggingface.co/datasets/cl-nagoya/ruri-v3-dataset-ft}{released data} contain 632,295 examples before upsampling.
}
\label{tab:fine-tuning-datasets-v3}
\end{table}

\para{Evaluation Results}
We train the final reranker, \hf{cl-nagoya/ruri-v3-reranker-310m}, on the filtered data shown in Table~\ref{tab:reranker-v3-datasets}.
Table~\ref{tab:reranker-result-v3} shows the results.
The preview model outperforms Ruri-Reranker large on all three datasets, despite having fewer parameters.
The largest difference between the preview and final models is observed on JQaRA, where nDCG@10 increases from 78.9 to 86.9.
The corresponding improvements on JaCWIR and MIRACL are 0.6 and 0.1 points, respectively.

\begin{table*}[p]
\ruriTableStyle
\centering
\tabcolsep 4.5pt
\begin{tabular}{lrccccccr}
\bhline
\tabH Model & \#Params. & Retrieval & STS & Class. & Rerank. & Clust. & Pair Cls. & Avg. \\
\bhline
\tabH \hf{cl-nagoya/sup-simcse-ja-base} & 111M & 49.64 & 82.05 & 73.47 & 91.83 & 51.79 & 62.57 & 63.36\\
\hf{cl-nagoya/sup-simcse-ja-large} & 337M & 37.62 & 83.18 & 73.73 & 91.48 & 50.56 & 62.51 & 58.88\\
\hf{cl-nagoya/unsup-simcse-ja-base} & 111M & 40.23 & 78.72 & 73.07 & 91.16 & 44.77 & 62.44 & 58.39\\
\hf{cl-nagoya/unsup-simcse-ja-large} & 337M & 40.53 & 80.56 & 74.66 & 90.95 & 48.41 & 62.49 & 59.58\\
\hf{pkshatech/GLuCoSE-base-ja} & 133M & 59.02 & 78.71 & 76.82 & 91.90 & 49.78 & 66.39 & 67.29\\
\hf{pkshatech/GLuCoSE-base-ja-v2} & 133M & 73.36 & 82.96 & 74.21 & 93.01 & 48.65 & 62.37 & 72.23\\
\hf{pkshatech/RoSEtta-base-ja} & 190M & 73.21 & 81.39 & 72.41 & 92.69 & 53.23 & 61.74 & 72.04\\
\hline
\tabH \hf{sentence-transformers/LaBSE} & 472M & 40.12 & 76.56 & 72.66 & 91.63 & 44.88 & 62.33 & 58.01\\
\hf{intfloat/multilingual-e5-small} & 118M & 67.27 & 80.07 & 67.62 & 93.03 & 46.91 & 62.19 & 67.71\\
\hf{intfloat/multilingual-e5-base} & 278M & 68.21 & 79.84 & 69.30 & 92.85 & 48.26 & 62.26 & 68.61 \\
\hf{intfloat/multilingual-e5-large} & 560M & 70.98 & 79.70 & 72.89 & 92.96 & 51.24 & 62.15 & 70.90\\
\hline
\tabH OpenAI/text-embedding-ada-002 & - & 64.38 & 79.02 & 69.75 & 93.04 & 48.30 & 62.40 & 67.21 \\
OpenAI/text-embedding-3-small & - & 66.39 & 79.46 & 73.06 & 92.92 & 51.06 & 62.27 & 69.18 \\
OpenAI/text-embedding-3-large & - & 74.48 & 82.52 & 77.58 & 93.58 & 53.32 & 62.35 & 74.05 \\
\hline
\tabH \hf{retrieva-jp/amber-base} & 132M & 73.40 & 77.81 & 76.14 & 93.27 & 48.05 & 64.03 & 72.12\\
\hf{retrieva-jp/amber-large} & 315M  & 75.40 & 79.32 & 77.14 & 93.54 & 48.73 & 60.97 & 73.22\\
\hline
\tabH \hf{sbintuitions/sarashina-embedding-v1-1b} & 1,224M & 77.61 & 82.71 & 78.37 & 93.74 & 53.86 & 62.00 & 75.50\\
\hf{pfnet/plamo-embedding-1b} & 1,051M & 79.94 & 83.14 & 77.20 & 93.57 & 53.47 & 62.37 & 76.10\\
\bhline
\multicolumn{9}{c}{\tabH Ruri v1} \\
\hline
\tabH \hf{cl-nagoya/ruri-small} & 68M & 69.41 & 82.79 & 76.22 & 93.00 & 51.19 & 62.11 & 71.53\\
\hf{cl-nagoya/ruri-base} & 111M & 69.82 & 82.87 & 75.58 & 92.91 & 54.16 & 62.38 & 71.91\\
\hf{cl-nagoya/ruri-large} & 337M & 73.02 & 83.13 & 77.43 & 92.99 & 51.82 & 62.29 & 73.31\\
\hline
\multicolumn{9}{c}{\tabH Ruri v2} \\
\hline
\tabH \hf{cl-nagoya/ruri-small-v2} & 68M & 73.94 & 82.91 & 76.17 & 93.20 & 51.58 & 62.32 & 73.30\\
\hf{cl-nagoya/ruri-base-v2} & 111M & 72.33 & 83.03 & 75.34 & 93.17 & 51.38 & 62.35 & 72.48\\
\hf{cl-nagoya/ruri-large-v2} & 337M & 76.34 & 83.17 & 77.18 & 93.21 & 52.14 & 62.27 & 74.55 \\
\hline
\multicolumn{9}{c}{\tabH Ruri v3} \\
\hline
\tabH \hf{cl-nagoya/ruri-v3-30m} & 37M & 78.08 & 82.48 & 74.80 & 93.00 & 52.12 & 62.40 & 74.51\\
\hf{cl-nagoya/ruri-v3-70m} & 70M & 79.96 & 79.82 & 76.97 & 93.27 & 52.70 & 61.75 & 75.48\\
\hf{cl-nagoya/ruri-v3-130m} & 132M & 81.89 & 79.25 & 77.16 & 93.31 & 55.36 & 62.26 & 76.55\\
\hf{cl-nagoya/ruri-v3-310m} & 315M & 81.89 & 81.22 & 78.66 & 93.43 & 55.69 & 62.60 & \textbf{77.24}\\
\bhline
\end{tabular}
\caption{
JMTEB results. The last column gives the mean over all 16 datasets. Pair Cls. denotes pair classification.
}
\label{tab:main-result-v3}
\end{table*}

\subsection{Fine-tuning}

\para{Dataset}
We fine-tune the models on the three NLI datasets from Section~\ref{sec:v1v2-ft} and the nine retrieval and QA datasets used for the v3 reranker (Table~\ref{tab:fine-tuning-datasets-v3}).
We upsample MKQA, JQaRA, MIRACL, and Mr.~TyDi fivefold.
We do not use the topic prefix during fine-tuning.

\para{Training Settings}
As in Ruri v2, we use reranker scores only for filtering.
We train for one epoch with a batch size of 512, a maximum length of 8,192 tokens, a temperature of 0.01, and seven hard negatives per example\footnote{The Japanese article~\cite{RuriJNLP} reported 15. The released models use seven.}.
We set the learning rate to $5\times10^{-6}$ for the 310M model and $10^{-5}$ for the other three models.

\begin{table*}[p]
\ruriTableStyle
\centering
\tabcolsep 4.5pt
\begin{tabular}{lccccccc}
\bhline
\tabH \multirow{2}{*}{Model} & \multirow{2}{*}{JaGovFaqs} & \multirow{2}{*}{JAQKET} & \multirow{2}{*}{Mr. TyDi} & \multicolumn{3}{c}{NLP Journal} & \multirow{2}{*}{Avg.} \\
 & & & & Abst.--Intro. & Title--Abst. & Title--Intro. & \\
\bhline
\tabH \hf{pkshatech/GLuCoSE-base-ja} & 63.88 & 39.82 & 30.28 & 78.26 & 82.06 & 59.82 & 59.02\\
\hf{pkshatech/GLuCoSE-base-ja-v2} & 69.79 & 67.29 & 41.86 & 90.29 & 95.11 & 75.80 & 73.36\\
\hf{pkshatech/RoSEtta-base-ja} & 65.96 & 65.33 & 36.73 & 95.54 & 94.08 & 81.63 & 73.21\\
\hf{retrieva-jp/amber-base} & 70.38 & 61.37 & 36.51 & 93.12 & 96.60 & 82.39 & 73.40\\
\hf{retrieva-jp/amber-large} & 72.81 & 67.56 & 38.00 & 93.13 & 96.84 & 84.08 & 75.40\\
\hline
\tabH \hf{intfloat/multilingual-e5-small} & 64.11 & 49.97 & 36.05 & 85.21 & 95.26 & 72.99 & 67.27\\
\hf{intfloat/multilingual-e5-base} & 65.34 & 50.67 & 38.38 & 87.10 & 94.73 & 73.05 & 68.21 \\
\hf{intfloat/multilingual-e5-large} & 70.30 & 58.78 & 43.63 & 86.00 & 94.70 & 72.48 & 70.98 \\
\hline
\tabH OpenAI/text-embedding-ada-002 & 61.02 & 42.56 & 14.51 & 94.99 & 91.23 & 81.98 & 64.38\\
OpenAI/text-embedding-3-small & 64.02 & 33.94 & 20.03 & 98.47 & 91.70 & 90.17 & 66.39\\
OpenAI/text-embedding-3-large & 72.41 & 48.21 & 34.88 & 99.33 & 96.55 & 95.47 & 74.48\\
\bhline
\multicolumn{8}{c}{\tabH Ruri v1} \\
\hline
\tabH \hf{cl-nagoya/ruri-small} & 73.65 & 48.44 & 33.43 & 87.69 & 97.17 & 76.09 & 69.41\\
\hf{cl-nagoya/ruri-base} & 74.56 & 50.12 & 35.45 & 86.89 & 96.57 & 75.31 & 69.82\\
\hf{cl-nagoya/ruri-large} & 76.68 & 61.74 & 38.03 & 87.12 & 96.58 & 77.97 & 73.02\\
\hline
\multicolumn{8}{c}{\tabH Ruri v2} \\
\hline
\tabH \hf{cl-nagoya/ruri-small-v2} & 74.32 & 62.36 & 42.47 & 89.56 & 98.10 & 76.86 & 73.94\\
\hf{cl-nagoya/ruri-base-v2} & 76.29 & 56.98 & 40.90 & 84.20 & 97.33 & 78.29 & 72.33\\
\hf{cl-nagoya/ruri-large-v2} & \textbf{78.11} & 65.55 & 46.58 & 89.27 & 97.78 & 80.74 & 76.34 \\
\hline
\multicolumn{8}{c}{\tabH Ruri v3} \\
\hline
\tabH \hf{cl-nagoya/ruri-v3-30m} & 72.29 & 63.19 & 41.20 & \textbf{99.43} & 97.07 & 95.28 & 78.08\\
\hf{cl-nagoya/ruri-v3-70m} & 74.48 & 67.77 & 45.03 & 99.16 & 97.18 & 96.16 & 79.96\\
\hf{cl-nagoya/ruri-v3-130m} & 76.64 & \textbf{73.28} & 47.43 & 99.40 & \textbf{98.13} & 96.45 & \textbf{81.89}\\
\hf{cl-nagoya/ruri-v3-310m} & 77.88 & 70.39 & \textbf{49.07} & 99.35 & 98.01 & \textbf{96.63} & \textbf{81.89}\\
\bhline
\end{tabular}
\caption{
Retrieval results (nDCG@10) on the six JMTEB retrieval datasets.
}
\label{tab:retrieval-result-v3}
\end{table*}

\subsection{Evaluation of Ruri v3}

We use the same 16 JMTEB datasets as in Section~\ref{sec:eval-v1v2}.
For Ruri v3, we set the maximum sequence length to 8,192 tokens and use the prefix corresponding to each task.

\para{Results}
Table~\ref{tab:main-result-v3} shows the evaluation results.
The average score increases with model size from 74.51 for Ruri v3 30M to 77.24 for Ruri v3 310M, the highest score among the models compared here.
Even the smallest model achieves an average score comparable to those of Ruri v2 large (74.55) and \texttt{text-embedding-3-large} (74.05).
Ruri v3 30M has 37M parameters, of which only 10M are outside the token embedding layer, and its embedding dimension is one fourth that of Ruri v2 large.

Ruri v3 310M outperforms Ruri v2 large by 5.55 points on retrieval, whereas Ruri v2 large outperforms Ruri v3 310M by 1.95 points on STS.

\para{Retrieval Performance}
Table~\ref{tab:retrieval-result-v3} shows the results for each retrieval dataset.
Ruri v3 310M improves most over Ruri v2 large on the two tasks of retrieving introductions.
When the abstract is used as the query, nDCG@10 increases from 89.27 to 99.35, and when the title is used, it increases from 80.74 to 96.63.
On the other hand, when retrieving the abstract from the title, the scores are 97.78 and 98.01, respectively.
Longer inputs may account for part of this difference, but the base models and training data also differ.

Ruri v3 130M and 310M achieve the same average retrieval score of 81.89 to two decimal places.
The 130M model performs better on JAQKET (73.28 vs.~70.39), whereas the 310M model performs better on Mr.~TyDi (49.07 vs.~47.43).

\clearpage
\raggedbottom
\section{Subsequent Work Using Ruri}
\label{sec:subsequent}

\para{Evaluation}
\citet{LiJMTEB2026} evaluated Ruri on an expanded version of JMTEB consisting of 28 datasets.
The average scores of Ruri v1 large, v2 large, and v3 310M were 71.69, 73.63, and 75.85, respectively.
Although the datasets differ from the 16 used in our experiments, the relative order of the three models is the same.
\citet{SuzukiLength} compared all seven Ruri v2 and v3 models using Japanese articles and their summaries to investigate the effect of input length on text embeddings.

\para{Use of Training Data}
In comparing encoder- and decoder-based sentence embedding models, \citet{Okada2026} sampled approximately 43 million pairs from 34 subsets of our v2 pre-training data and used approximately 630,000 examples from our v3 fine-tuning data.
\citet{TatenoBekko} extended our method of constructing text pairs to multilingual retrieval and used the v3 fine-tuning data to train Bekko Embedding.

\para{Model Development}
\citet{TatenoJFWIR} used Ruri v3 30M to embed approximately 64 million Japanese Web documents for hard negative mining in JFWIR.
Using JFWIR, \citet{Kojima2026} distilled Ruri v3 130M into Ruri v3 70M at three embedding dimensions.
When the embeddings were truncated to 128 dimensions, their method improved the average nDCG@10 on 11 retrieval datasets from 65.45 to 67.93 with $k=3$, where $k$ is the maximum rank of a positive document retained for distillation.

In addition to the fine-tuned models, the contrastively pre-trained models have been used to develop rerankers.
For example, \citet{TatenoRerank} used all layers of Ruri-PT v3 30M for the xsmall reranker and only layers 0, 2, and 4 for the tiny reranker.
Ruri-Reranker v3 310M was also used to initialize the Japanese decision model Saihai-310M~\cite{TatenoSaihai} and as a baseline for passage reranking~\cite{Ichikawa2026}.

\para{Dataset Construction and Analysis}
In constructing Omni-JDocVQA, \citet{Kajikawa2026} used Ruri v3 310M both to cluster documents for sampling and to retrieve candidate documents for generated questions.
\citet{Narita2026} used the same model to remove similar questions from synthetic QA data before fine-tuning it on the remaining examples.
Using Ruri v3 310M, \citet{Nishikawa2026} compared the cosine similarities of query pairs from search sessions with those of adjacent Wikipedia sentences and found a larger margin over random negatives for the query pairs.

\para{Applications}
\citet{Toyoshima2026} used Ruri v2 large with BERTopic to analyze posts on Yahoo! Chiebukuro concerning children's cafeterias.
Ruri v3 130M has been used for candidate retrieval in entity disambiguation~\cite{Sawada2026} and for matching clauses across contracts~\cite{Doi2026}.
In the financial domain, \citet{Ito2025} used Ruri v3 310M to embed the titles of corporate disclosures, whereas \citet{Shirafuji2026} combined the same model with TF--IDF to locate answer cells in tables in securities reports.
\citet{Minamoto2026} also used Ruri v3 310M embeddings as input to a support vector classifier for detecting sensitive personal information.

\section{Conclusion}

We reported the development of Ruri v2 and v3, general-purpose Japanese text embedding models.
For Ruri v2, we found that averaging the parameters of models pre-trained on two different datasets improved retrieval performance for all three model sizes.
For Ruri v3, we diversified the training data and extended the maximum input length from 512 to 8,192 tokens.
The improvement was particularly large when retrieving the introduction of a paper from its title or abstract.

In future work, we would like to examine the effect of input length on long-document retrieval.
We are particularly interested in comparing single-vector representations with multi-vector models such as ColBERT~\cite{Khattab2020ColBERT}, which can match query tokens to different parts of a document.
We would also like to extend Ruri to Japanese--English retrieval and develop multimodal embedding models for retrieving images and audio using Japanese text queries.

\section*{Acknowledgments}

This work was partially supported by JSPS KAKENHI Grant Numbers JP23KJ1134 and JP24H00727, and by JST CREST Grant Number JPMJCR22D1.

\flushbottom

\bibliography{ruri}

\end{document}